%% file: main.tex
\documentclass[11pt]{article}
\providecommand*{\PaperTitle}{GraphGram: Compressing LLM Input Embeddings with Shared Spelling Graphs}
\date{}

\ExplSyntaxOn
\cs_generate_variant:Nn \clist_const:Nn { Ne }
\cs_generate_variant:Nn \clist_if_in:NnF { NeF }
\cs_generate_variant:Nn \str_lowercase:n { V }
\cs_generate_variant:Nn \msg_fatal:nnn { nne }
\newcommand*{\ArxivFigureExtensions}{.pdf,.png,.jpg,.jpeg}
\clist_const:Ne \c__arxiv_figure_ext_clist {\tl_to_str:e {\ArxivFigureExtensions}}
\str_new:N \l__arxiv_figure_ext_str
\msg_new:nnn {arxiv-figures}{format}
  { Figure~'#1'~requires~an~explicit~supported~extension:~
    \clist_use:Nn \c__arxiv_figure_ext_clist {,~}.~Convert~it~before~submission. }
\NewDocumentCommand \__arxiv_includegraphics {s O{} o m}
  {
    \file_parse_full_name:nNNN {#4} \l_tmpa_str \l_tmpb_str \l__arxiv_figure_ext_str
    \clist_if_in:NeF \c__arxiv_figure_ext_clist {\str_lowercase:V \l__arxiv_figure_ext_str}
      {\msg_fatal:nne {arxiv-figures}{format}{#4}}
    \IfBooleanTF{#1}{\tl_set:Nn \l_tmpa_tl {\__arxiv_original_graphics*}}
                    {\tl_set:Nn \l_tmpa_tl {\__arxiv_original_graphics}}
    \IfNoValueTF{#3}{\l_tmpa_tl [#2]{#4}}{\l_tmpa_tl [#2][#3]{#4}}
  }
\AddToHook{package/graphicx/after}{
  \NewCommandCopy \__arxiv_original_graphics \includegraphics
  \cs_set_eq:NN \includegraphics \__arxiv_includegraphics
}
\AddToHook{package/svg/after}{
  \RenewDocumentCommand \includesvg {O{} m}{\msg_fatal:nnn {arxiv-figures}{format}{#2}}
}
\ExplSyntaxOff

\AddToHook{package/babel/after}{
  \babelfont{rm}[Extension=.otf,UprightFont=*-regular,BoldFont=*-bold,ItalicFont=*-italic,BoldItalicFont=*-bolditalic]{texgyretermes}
}

\makeatletter

\usepackage[verbose=true,letterpaper]{geometry}
\AtBeginDocument{
  \newgeometry{
    textheight=9in,
    textwidth=6.5in,
    top=1in,
    headheight=14pt,
    headsep=25pt,
    footskip=30pt
  }
}

\newcommand{\headeright}{A Preprint}
\newcommand{\undertitle}{A Preprint}
\newcommand{\shorttitle}{\@title}

\usepackage{fancyhdr}
\fancyheadoffset{0pt}
\def\keywordname{{\bfseries \emph{Keywords}}}%
\def\keywords#1{\par\addvspace\medskipamount{\rightskip=0pt plus1cm
\def\and{\ifhmode\unskip\nobreak\fi\ $\cdot$
}\noindent\keywordname\enspace\ignorespaces#1\par}}

\renewcommand{\normalsize}{%
  \@setfontsize\normalsize\@xpt\@xipt
  \abovedisplayskip      7\p@ \@plus 2\p@ \@minus 5\p@
  \abovedisplayshortskip \z@ \@plus 3\p@
  \belowdisplayskip      \abovedisplayskip
  \belowdisplayshortskip 4\p@ \@plus 3\p@ \@minus 3\p@
}
\normalsize
\renewcommand{\small}{%
  \@setfontsize\small\@ixpt\@xpt
  \abovedisplayskip      6\p@ \@plus 1.5\p@ \@minus 4\p@
  \abovedisplayshortskip \z@  \@plus 2\p@
  \belowdisplayskip      \abovedisplayskip
  \belowdisplayshortskip 3\p@ \@plus 2\p@   \@minus 2\p@
}
\renewcommand{\footnotesize}{\@setfontsize\footnotesize\@ixpt\@xpt}
\renewcommand{\scriptsize}{\@setfontsize\scriptsize\@viipt\@viiipt}
\renewcommand{\tiny}{\@setfontsize\tiny\@vipt\@viipt}
\renewcommand{\large}{\@setfontsize\large\@xiipt{14}}
\renewcommand{\Large}{\@setfontsize\Large\@xivpt{16}}
\renewcommand{\LARGE}{\@setfontsize\LARGE\@xviipt{20}}
\renewcommand{\huge}{\@setfontsize\huge\@xxpt{23}}
\renewcommand{\Huge}{\@setfontsize\Huge\@xxvpt{28}}

\providecommand{\section}{}
\renewcommand{\section}{%
  \@startsection{section}{1}{\z@}%
                {-2.0ex \@plus -0.5ex \@minus -0.2ex}%
                { 1.5ex \@plus  0.3ex \@minus  0.2ex}%
                {\large\bf\raggedright}%
}
\providecommand{\subsection}{}
\renewcommand{\subsection}{%
  \@startsection{subsection}{2}{\z@}%
                {-1.8ex \@plus -0.5ex \@minus -0.2ex}%
                { 0.8ex \@plus  0.2ex}%
                {\normalsize\bf\raggedright}%
}
\providecommand{\subsubsection}{}
\renewcommand{\subsubsection}{%
  \@startsection{subsubsection}{3}{\z@}%
                {-1.5ex \@plus -0.5ex \@minus -0.2ex}%
                { 0.5ex \@plus  0.2ex}%
                {\normalsize\bf\raggedright}%
}
\providecommand{\paragraph}{}
\renewcommand{\paragraph}{%
  \@startsection{paragraph}{4}{\z@}%
                {1.5ex \@plus 0.5ex \@minus 0.2ex}%
                {-1em}%
                {\normalsize\bf}%
}
\providecommand{\subparagraph}{}
\renewcommand{\subparagraph}{%
  \@startsection{subparagraph}{5}{\z@}%
                {1.5ex \@plus 0.5ex \@minus 0.2ex}%
                {-1em}%
                {\normalsize\bf}%
}

\newlength{\@abovecaptionskip}
\newlength{\@belowcaptionskip}

\renewcommand{\footnoterule}{\kern-3\p@ \hrule width 12pc \kern 2.6\p@}
\def\@listi  {\leftmargin\leftmargini}
\def\@listii {\leftmargin\leftmarginii
              \labelwidth\leftmarginii
              \advance\labelwidth-\labelsep
              \topsep  2\p@ \@plus 1\p@    \@minus 0.5\p@
              \parsep  1\p@ \@plus 0.5\p@ \@minus 0.5\p@
              \itemsep \parsep}
\def\@listiii{\leftmargin\leftmarginiii
              \labelwidth\leftmarginiii
              \advance\labelwidth-\labelsep
              \topsep    1\p@ \@plus 0.5\p@ \@minus 0.5\p@
              \parsep    \z@
              \partopsep 0.5\p@ \@plus 0\p@ \@minus 0.5\p@
              \itemsep \topsep}
\def\@listiv {\leftmargin\leftmarginiv
              \labelwidth\leftmarginiv
              \advance\labelwidth-\labelsep}
\def\@listv  {\leftmargin\leftmarginv
              \labelwidth\leftmarginv
              \advance\labelwidth-\labelsep}
\def\@listvi {\leftmargin\leftmarginvi
              \labelwidth\leftmarginvi
              \advance\labelwidth-\labelsep}

\providecommand{\maketitle}{}
\renewcommand{\maketitle}{%
  \par
  \begingroup
    \renewcommand{\thefootnote}{\fnsymbol{footnote}}
    \long\def\@makefntext##1{%
      \parindent 1em\noindent
      \hbox to 1.8em{\hss $\m@th ^{\@thefnmark}$}##1
    }
    \thispagestyle{empty}
    \@maketitle
    \@thanks
  \endgroup
  \let\maketitle\relax
  \let\thanks\relax
}

\newcommand{\@toptitlebar}{
  \hrule height 2\p@
  \vskip 0.25in
  \vskip -\parskip%
}
\newcommand{\@bottomtitlebar}{
  \vskip 0.29in
  \vskip -\parskip
  \hrule height 2\p@
  \vskip 0.09in%
}

\providecommand{\@maketitle}{}
\renewcommand{\@maketitle}{%
  \vbox{%
    \hsize\textwidth
    \linewidth\hsize
    \vskip 0.1in
    \@toptitlebar
    \centering
    {\LARGE\sc \@title\par}
    \@bottomtitlebar
    \textsc{\undertitle}\\
    \vskip 0.1in
    \def\And{%
      \end{tabular}\hfil\linebreak[0]\hfil%
      \begin{tabular}[t]{c}\bf\rule{\z@}{24\p@}\ignorespaces%
    }
    \def\AND{%
      \end{tabular}\hfil\linebreak[4]\hfil%
      \begin{tabular}[t]{c}\bf\rule{\z@}{24\p@}\ignorespaces%
    }
    \begin{tabular}[t]{c}\bf\rule{\z@}{24\p@}\@author\end{tabular}%
  \vskip 0.4in \@minus 0.1in \center{\@date}   \vskip 0.2in
  }
}

\newcommand{\ftype@noticebox}{8}
\newcommand{\@notice}{%
  \enlargethispage{2\baselineskip}%
  \@float{noticebox}[b]%
    \footnotesize\@noticestring%
  \end@float%
}

\renewenvironment{abstract}
{
  \centerline
  {\large \bfseries \scshape Abstract}
  \begin{quote}
}
{
  \end{quote}
}

\makeatother

    \AddToHook{cmd/normalsize/after}{\fontsize{11pt}{13.2pt}\selectfont}
    \normalsize
    \usepackage{caption}
    \DeclareCaptionFont{paperTen}{\fontsize{10pt}{12pt}\selectfont}
    \usepackage[authoryear,round]{natbib}
    \usepackage[hidelinks]{hyperref}

\usepackage{graphicx}
\usepackage{microtype}
\usepackage{amsmath,amssymb}
\usepackage{xcolor,colortbl}
\usepackage{booktabs,multirow}
\usepackage{siunitx}
\usepackage[english]{babel}

\ExplSyntaxOn
\tl_new:N \l__csv_values_row_tl
\tl_new:N \l__csv_values_cell_tl
\tl_new:N \l__csv_values_key_tl
\clist_new:N \l__csv_values_columns_clist
\prop_new:N \g__csv_values_prop
\msg_new:nnn { csv-values } { malformed } { Malformed~numeric~CSV:~#1. }
\msg_new:nnn { csv-values } { duplicate } { Duplicate~result~field:~#1. }
\msg_new:nnn { csv-values } { unknown } { Unknown~result~field:~#1. }
\msg_new:nnn { csv-values } { empty } { Empty~operand:~#1. }

\NewExpandableDocumentCommand \DTLfetchValue { m m m m }
  {
    \str_if_eq:nnTF {#2} {key}
      {
        \prop_if_in:NnTF \g__csv_values_prop {#1/#3/#4}
          {
            \exp_args:Ne \tl_if_empty:nTF { \prop_item:Nn \g__csv_values_prop {#1/#3/#4} }
              { \msg_expandable_error:nnn {csv-values} {empty} {#1/#3/#4} }
              { \prop_item:Nn \g__csv_values_prop {#1/#3/#4} }
          }
          { \msg_expandable_error:nnn {csv-values} {unknown} {#1/#3/#4} }
      }
      { \msg_expandable_error:nnn {csv-values} {unknown} {#1/#2} }
  }

\cs_new_protected:Npn \csv_values_if_present:nnnTF #1#2#3#4#5
  {
    \prop_get:NnNTF \g__csv_values_prop {#1/#2/#3} \l_tmpa_tl
      { \tl_if_empty:VTF \l_tmpa_tl {#5} {#4} }
      { \msg_fatal:nnn {csv-values} {unknown} {#1/#2/#3} }
  }

\cs_new_protected:Npn \csv_values_define:nnnn #1#2#3#4
  {
    \prop_if_in:NnT \g__csv_values_prop {#1/#2/#3}
      { \msg_fatal:nnn {csv-values} {duplicate} {#1/#2/#3} }
    \prop_gput:Nne \g__csv_values_prop {#1/#2/#3} {\fp_eval:n{#4}}
  }
\ExplSyntaxOff
\input{results-data.tex}

\ExplSyntaxOn
\csv_values_define:nnnn {derived}{latin_rows}{value}
  { \DTLfetchValue{study}{key}{latin_ascii_letters}{value}
    + \DTLfetchValue{study}{key}{latin_ascii_other}{value}
    + \DTLfetchValue{study}{key}{latin_extended_letters}{value}
    + \DTLfetchValue{study}{key}{latin_extended_symbols}{value} }
\csv_values_define:nnnn {derived}{latin_payload_bytes}{value}
  { \DTLfetchValue{derived}{key}{latin_rows}{value}
    * \DTLfetchValue{study}{key}{teacher_dimension}{value}
    * \DTLfetchValue{study}{key}{bf16_bytes_per_value}{value} }
\csv_values_define:nnnn {derived}{latin_heldout_d8_selected_ratio}{value}
  { \DTLfetchValue{derived}{key}{latin_payload_bytes}{value}
    / \DTLfetchValue{qwen}{key}{27b.latin.heldout.gin-d8-h512}{export_bytes_avg} }
\csv_values_define:nnnn {derived}{latin_heldout_d8_ppl_change_pct}{value}
  { 100 * ( \DTLfetchValue{qwen}{key}{27b.latin.heldout.gin-d8-h512}{perplexity_avg}
    / \DTLfetchValue{qwen}{key}{27b.latin.heldout.original}{perplexity_avg} - 1 ) }
\ExplSyntaxOff

\ExplSyntaxOn
\cs_new_eq:NN \__table_cell_style:nnnn \use_none:nnnn
\NewDocumentCommand \TableCell { m m m m m }
  {
    \csv_values_if_present:nnnTF {#1}{#2}{#3}
      {
        \__table_cell_style:nnnn {#1}{#2}{#3}{\DTLfetchValue{#1}{key}{#2}{#3}}
        \num[evaluate-expression,round-mode=places,round-precision=#4,group-digits=none]
          {#5 * (\DTLfetchValue{#1}{key}{#2}{#3})}
      }
      {---}
  }
\ExplSyntaxOff

\ExplSyntaxOn
\cs_generate_variant:Nn \prop_put:Nnn { Nne }
\cs_generate_variant:Nn \prop_item:Nn { Ne }
\cs_generate_variant:Nn \str_if_eq:nnT { eeT }
\cs_generate_variant:Nn \tl_set:Nn { Ne }
\prop_new:N \l__table_rank_first_prop
\prop_new:N \l__table_rank_second_prop
\prop_new:N \l__table_rank_sign_prop
\tl_new:N \l__table_rank_source_tl
\cs_new:Npn \__table_rank_score:nn #1#2
  { \prop_item:Nn \l__table_rank_sign_prop {#1} (#2) }

\NewDocumentCommand \TableRankSetup { m m m }
  {
    \tl_set:Nn \l__table_rank_source_tl {#1}
    \cs_set_eq:NN \__table_rank_group:n #2
    \prop_clear:N \l__table_rank_first_prop
    \prop_clear:N \l__table_rank_second_prop
    \prop_clear:N \l__table_rank_sign_prop
    \clist_map_inline:nn {#3}{\prop_put:Nnn \l__table_rank_sign_prop {##1}{-}}
    \prop_map_inline:Nn \g__csv_values_prop {\__table_rank_index:w ##1\q_stop {##2}}
    \cs_set_eq:NN \__table_cell_style:nnnn \__table_rank_shade:nnnn
  }
\cs_new_protected:Npn \__table_rank_index:w #1/#2/#3\q_stop #4
  {
    \str_if_eq:eeT {#1}{\l__table_rank_source_tl}
      {
        \tl_if_empty:nF {#4}
          {\exp_args:Ne \__table_rank_record:nnn {\__table_rank_group:n {#2}}{#3}{#4}}
      }
  }
\cs_new_protected:Npn \__table_rank_record:nnn #1#2#3
  {
    \tl_if_empty:nF {#1}
      {
        \fp_set:Nn \l_tmpa_fp {\__table_rank_score:nn {#2}{#3}}
        \prop_get:NnNF \l__table_rank_first_prop {#1/#2} \l_tmpa_tl {\tl_set:Nn \l_tmpa_tl {-inf}}
        \prop_get:NnNF \l__table_rank_second_prop {#1/#2} \l_tmpb_tl {\tl_set:Nn \l_tmpb_tl {-inf}}
        \fp_compare:nTF {\l_tmpa_fp > \l_tmpa_tl}
          {
            \prop_put:NnV \l__table_rank_second_prop {#1/#2} \l_tmpa_tl
            \prop_put:Nne \l__table_rank_first_prop {#1/#2} {\fp_use:N \l_tmpa_fp}
          }
          {
            \fp_compare:nT {\l_tmpb_tl < \l_tmpa_fp < \l_tmpa_tl}
              {\prop_put:Nne \l__table_rank_second_prop {#1/#2} {\fp_use:N \l_tmpa_fp}}
          }
      }
  }
\cs_new_protected:Npn \__table_rank_shade:nnnn #1#2#3#4
  {
    \str_if_eq:eeT {#1}{\l__table_rank_source_tl}
      {
        \tl_set:Ne \l_tmpa_tl {\__table_rank_group:n {#2}}
        \tl_if_empty:NF \l_tmpa_tl
          {
            \fp_compare:nTF {\__table_rank_score:nn {#3}{#4} = \prop_item:Ne \l__table_rank_first_prop {\l_tmpa_tl/#3}}
              {\cellcolor[HTML]{FFC4C2}}
              {
                \fp_compare:nT {\__table_rank_score:nn {#3}{#4} = \prop_item:Ne \l__table_rank_second_prop {\l_tmpa_tl/#3}}
                  {\cellcolor[HTML]{FFEAEA}}
              }
          }
      }
  }
\ExplSyntaxOff

\title{\PaperTitle}
\author{Chenyang Zhao \\
  Computer Network Information Center of the Chinese Academy of Sciences \\
  \texttt{zhaocy@cnic.cn}}

\begin{document}
\maketitle

\begin{abstract}
A pretrained language model stores a separate input vector for each token, including tokens that share much of their spelling.
We present GraphGram, which reconstructs selected input rows from exact token spellings while keeping the tokenizer and decoder fixed.
When two token spellings share a constituent built from the same ordered parts, their graphs reuse its hidden representation.
On Qwen3.8-27B, the selected dense ASCII/Latin rows occupy \num[round-mode=places,round-precision=1]{\DTLfetchValue{derived}{key}{latin_heldout_d8_selected_ratio}{value}} times as many bytes as the complete GraphGram export when a graph isomorphism network composes the byte-pair encoding graph.
With this replacement, mean perplexity on held-out WikiText-103 rises by \num[round-mode=places,round-precision=1]{\DTLfetchValue{derived}{key}{latin_heldout_d8_ppl_change_pct}{value}}\% over the unchanged model across \num{\DTLfetchValue{qwen}{key}{27b.latin.heldout.gin-d8-h512}{n}} independently trained fits.
CARVQ, which uses residual quantization and a learned correction, achieves higher mean row cosine similarity than GraphGram on the same rows. The ranking reverses on held-out text: the frozen decoder has higher mean perplexity with CARVQ (\num[round-mode=places,round-precision=2]{\DTLfetchValue{qwen}{key}{27b.latin.heldout.carvq2-k4}{perplexity_avg}}) than with GraphGram (\num[round-mode=places,round-precision=2]{\DTLfetchValue{qwen}{key}{27b.latin.heldout.gin-d8-h512}{perplexity_avg}}).
\end{abstract}

\section{Introduction}
\label{sec:introduction}

\begin{figure}[t]
  \centering
  \includegraphics[width=77mm]{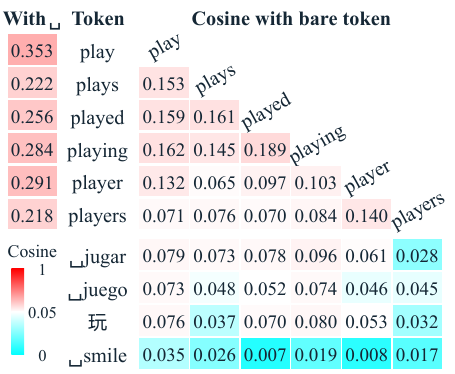}
  \caption{Cosine similarity in Qwen3.8-27B's frozen input table. Left: each English \textit{play} form and its leading-space variant. Right: each row token and the bare token above each column. The bottom rows compare words across spellings and languages. Each label denotes one native token; \texttt{\textvisiblespace} marks a literal leading space. The common color scale runs from cyan at 0 to white at 0.05, then to red at 1.}
  \label{fig:play-family}
\end{figure}

A pretrained language model stores a separate input vector for each vocabulary entry, even when entries share much of their spelling. Figure~\ref{fig:play-family} compares these vectors in a frozen input table. Among the English \textit{play} forms shown, each bare token is closer to its own leading-space variant than to any other bare family member. Each is also closer to Spanish \textit{jugar} (to play) and \textit{juego} (I play or game), and to Mandarin \textit{wán} (to play), than to English \textit{smile}. These patterns suggest that a shared function of spelling could learn some of the variation among input embeddings, even though spelling alone cannot explain all of it. We test this compression hypothesis by storing a learned reconstruction function in place of selected rows and measuring the effect on the frozen decoder.

Char2Subword learns to reconstruct pretrained subword embeddings from character sequences and uses them in a frozen Transformer \citep{aguilar-etal-2021-char2subword-extending}. CARVQ takes a different route: it encodes each input row using residual quantization and a learned correction, then measures perplexity after replacement in a frozen decoder \citep{gou-etal-2025-carvq}. These approaches suggest two places to store information about a token: in a function of its spelling or in a code assigned to its row. We study what a spelling-based encoder can gain by reusing parts of that function across vocabulary entries.

A fragment that recurs in two tokens can have one intermediate representation even when the tokens need different final vectors. For example, if the spelling routes for \texttt{play} and \texttt{player} contain the same construction of \texttt{play}, both can use that state. The longer route then combines it with the remaining letters in order. Sharing a constituent in this way leaves the tokenizer free to distinguish the complete spellings.

We make three contributions:
\begin{itemize}
  \item We introduce \textbf{GraphGram}, which reconstructs selected rows of a pretrained input embedding table from exact token spellings (Section~\ref{sec:method}). Each selected token ID identifies its own root on a spelling graph. Tokens can thus share intermediate representations while retaining distinct input vectors for the frozen decoder.

  \item On Qwen3.8-27B, GraphGram achieves \num[round-mode=places,round-precision=1]{\DTLfetchValue{derived}{key}{latin_heldout_d8_selected_ratio}{value}}$\times$ compression of the selected ASCII/Latin input rows. This counts the complete export, including the byte-pair encoding graph and the graph isomorphism network (GIN) that composes its nodes. Across \num{\DTLfetchValue{qwen}{key}{27b.latin.heldout.gin-d8-h512}{n}} fits, mean perplexity on held-out WikiText-103 rises by \num[round-mode=places,round-precision=1]{\DTLfetchValue{derived}{key}{latin_heldout_d8_ppl_change_pct}{value}}\% relative to the original model.

  \item Row similarity and decoder perplexity rank the two compressors differently. On the same Qwen3.8-27B rows, our CARVQ adaptation achieves higher mean cosine similarity than GraphGram (\num[round-mode=places,round-precision=3]{\DTLfetchValue{qwen}{key}{27b.latin.heldout.carvq2-k4}{mean_cosine_avg}} versus \num[round-mode=places,round-precision=3]{\DTLfetchValue{qwen}{key}{27b.latin.heldout.gin-d8-h512}{mean_cosine_avg}}). After replacement, mean held-out perplexity is also higher with CARVQ (\num[round-mode=places,round-precision=2]{\DTLfetchValue{qwen}{key}{27b.latin.heldout.carvq2-k4}{perplexity_avg}} versus \num[round-mode=places,round-precision=2]{\DTLfetchValue{qwen}{key}{27b.latin.heldout.gin-d8-h512}{perplexity_avg}}).
\end{itemize}
\section{Related Work}
\label{sec:related}

\subsection{LLM Tokenizer Construction}

A tokenizer determines which sequences of text receive vocabulary entries; language-model training learns the input vector associated with each entry. Byte-pair encoding (BPE) builds a vocabulary by counting adjacent symbol pairs in a training corpus, merging the most frequent pair into a new symbol, and repeating until the vocabulary budget is reached \citep{sennrich-etal-2016-neural}. In byte-level BPE, the initial symbols represent bytes. At inference, the tokenizer splits text into pieces according to its pre-tokenization rules and applies eligible merges within each piece in their learned order. The resulting tokens map to fixed IDs, so a subword can have its own embedding even when its spelling can be assembled from shorter tokens.

The original Qwen tokenizer starts from the \texttt{cl100k\_base} vocabulary in tiktoken, adds frequent Chinese characters and words as well as entries from other languages, and splits numbers into individual digits \citep{bai2023qwentechnicalreport}. Qwen2 retains that byte-level BPE tokenizer and distinguishes its regular vocabulary and control tokens from the larger embedding table allocated for distributed training \citep{yang2024qwen2technicalreport}. For the Qwen3.8-27B checkpoint evaluated here, the \href{https://huggingface.co/Qwen/Qwen3.8-27B/blob/main/tokenizer.json}{released tokenizer} gives a concrete example: in isolation, \textit{jugar} splits into \texttt{j} and \texttt{ugar}, whereas the same word preceded by a space is a single token (Figure~\ref{fig:play-family}). GraphGram preserves that segmentation. Its auxiliary spelling grammar is learned over selected vocabulary entries to reconstruct their input vectors after the native tokenizer has assigned IDs.

\subsection{Learning embeddings from spelling}

fastText shares character $n$-grams across words \citep{bojanowski-etal-2017-enriching}. Recursive morphology models instead compose stems and affixes \citep{luong-etal-2013-better,pmlr-v32-botha14}. MIMICK makes the distinction between learning embeddings and reconstructing them explicit: it trains a character encoder to predict existing word vectors \citep{pinter-etal-2017-mimicking}. Char2Subword applies related supervision to pretrained subword embeddings and evaluates the resulting replacements in a frozen Transformer \citep{aguilar-etal-2021-char2subword-extending}. GraphGram asks whether sharing intermediate spelling constituents across known token IDs offers a better storage--fidelity tradeoff than encoding each complete spelling independently.

\subsection{Embedding-table compression}

Codebook methods store discrete codes per token and share the vectors those codes select \citep{shu2018compressing}; tensor methods factor the embedding matrix or its individual rows \citep{hrinchuk-etal-2020-tensorized,xu2023tensorgpt}. MorphTE also uses morphological structure when forming tensorized embeddings \citep{gan2022morphte}. CARVQ is a direct post-training comparator: it approximates pretrained input rows with grouped residual quantization and a learned correction, then evaluates the frozen decoder after replacement \citep{gou-etal-2025-carvq}. We compare a CARVQ adaptation with spelling-based reconstruction on the same native IDs, counting the stored codes or spelling routes alongside shared parameters and measuring perplexity after replacement.

BPE determines how a spelling maps to token IDs but leaves the corresponding input vectors to the language model. Char2Subword predicts each vector from its token's spelling, whereas CARVQ reconstructs it from codes stored for that row. Neither tests whether different native IDs can reuse the same intermediate vector for a shared spelling fragment. Graph inference systems reuse intermediate states across batches \citep{tgopt:ppopp23} or merge repeated computation subtrees \citep{bause2024redundancy}, but these techniques do not establish how well a reconstructed input row serves a frozen decoder. We evaluate constituent sharing in GraphGram by counting all bytes needed to reconstruct the selected rows and measuring how substituting those rows changes perplexity with the tokenizer and decoder fixed.
\section{Methodology}
\label{sec:method}

We study three pretrained language models: Qwen3.8-27B, Qwen3.5-9B-Base, and MiniCPM5-1B-Base. For each base model, we fit a separate GraphGram generator to reconstruct selected rows of its frozen input embedding table. The model's vocabulary supplies the token spellings, and its input table supplies both the character vectors and the reconstruction targets. The notation below refers to one base model at a time. Figures~\ref{fig:encoder-paths} and~\ref{fig:embedding-fit} illustrate Qwen3.8-27B; the held-out result in the introduction is also for that model.

\subsection{Reconstructing a base model's input rows}

Let $E\in\mathbb{R}^{V_E\times d}$ be the base model's frozen input table, where $V_E$ counts allocated rows (including any padding) and $d$ is the embedding dimension. For each selected multi-character token ID $t\in\mathcal{S}$, the training pair is its exact spelling $s_t$ and its native row $e_t=E[t]$. We preserve case, leading spaces, and diacritics. Lookup uses the original ID: tokenizing the displayed spelling in isolation need not recover that same ID. The objective is to reconstruct known rows; held-out text tests how the frozen decoder behaves when those rows replace the originals.

\subsection{Construction of spelling graphs}

Each selected ID identifies a root in an ordered spelling graph. We write $G_t$ for that root and its dependencies. Two tokens can share a node when they use the same derivation of a constituent. Equal substrings alone need not have equal derivations. Ordered edges preserve repeated children and their positions, so expanding a token root recovers its exact spelling.

\begin{figure*}[t]
  \centering
  \includegraphics[width=160mm]{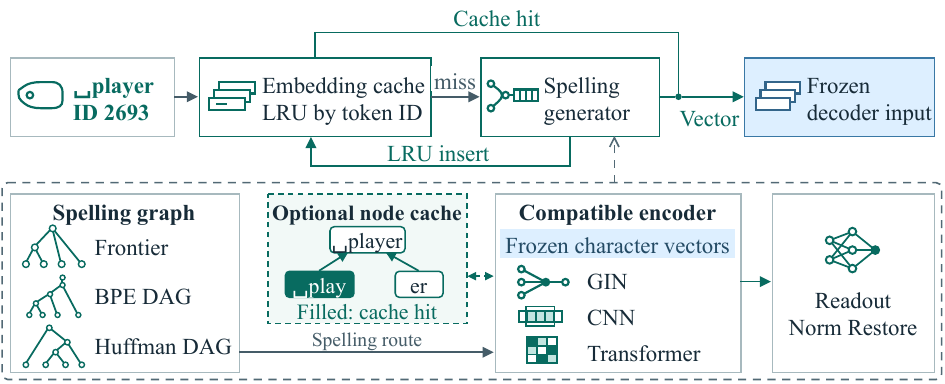}
  \caption{GraphGram lookup for the Qwen3.8-27B token \texttt{player} preceded by a space (\texttt{\textvisiblespace}). The upper cache returns a completed embedding by native token ID. On a miss, the generator follows the spelling route shown below. The cache inset shows the final binary merge in the English BPE DAG: the encoder combines the leading-space \texttt{play} constituent (filled if cached) with \texttt{er}. It then computes the token root, applies readout, and restores the norm. The three sketches at left illustrate alternative graph constructions.}
  \label{fig:encoder-paths}
\end{figure*}

\textbf{Frontier and BPE DAG.} For the full ASCII/Latin scope, we learn an auxiliary byte-pair encoding (BPE) grammar from its token spellings \citep{sennrich-etal-2016-neural}. In the Frontier representation, the token root takes the remaining ordered fragments as its children; each fragment is itself built from character sources. The BPE DAG adds binary merges until one constituent spans the spelling, then attaches that constituent to a unary token root. Both constructions reuse compatible rule nodes across tokens. Neither changes the base model's tokenizer.

For the reduced ASCII/Latin fits, we keep the learned grammar and the graphs of retained tokens fixed. We exclude selected whitespace sequences, triple quotes, and frequent punctuation and operator tokens from the fitting targets. In Python, indentation can delimit a block and quotes can delimit a string; these structural roles differ from the lexical role of a word. The exclusion applies to specific native IDs, not to keywords or built-ins as classes. An excluded spelling can still occur inside another token's graph, but its own ID always retrieves the original vector. We refit the generator on the remaining targets and renormalize their frequency weights.

\textbf{Huffman DAG.} We estimate chunk costs from vocabulary substring counts using Huffman code lengths. Dynamic programming finds an ordered split of minimum total cost for the spelling body; recursive splits define its reusable nodes. A leading nonletter prefix stays intact and rejoins the body at the root, so a word and its prefixed form can share the same body. The encoder follows these spelling dependencies, not the Huffman code tree.

\subsection{Graph feature extraction}
\label{sec:graph-features}

For an eligible character $c$, the frozen source table stores $A[c]=E[t_c]$ at its native ID $t_c$. Let $F_{\mathrm{gf}}$ denote the graph neural network that extracts the token's root feature and $R$ the MLP that reads it out. For every graph backbone the interface is
\begin{equation}
\label{eq:graph-features}
\begin{aligned}
h_t &= F_{\mathrm{gf}}(G_t,A;\theta_g) \in \mathbb{R}^{H},\\
z_t &= R(h_t;\theta_r) \in \mathbb{R}^{d}.
\end{aligned}
\end{equation}
Here $H$ is the graph width. Each character leaf starts from $h_c=N(P(A[c]))$, where $P$ is a learned affine projection and $N$ is a shared RMS normalization ($\epsilon=\num{\DTLfetchValue{study}{key}{graph_rms_epsilon}{value}}$). The extractor visits children before parents and computes each shared node once per batch. The readout applies two affine layers with GELU between them. It acts only on the root; its output $z_t$ is the predicted row before norm restoration.

\textbf{Shared node update.} For the GIN and the two local backbones compared on the BPE DAG, let $u_j$ be the $j$th of node $v$'s $k_v$ children. The ordered child messages $M_v=(m_{v,1},\ldots,m_{v,k_v})$ and parent state are
\begin{equation}
\label{eq:graph-update}
\begin{aligned}
m_{v,j} &= \operatorname{GELU}(h_{u_j}+\rho_{v,j}+p_j),\\
a_v &= (1+\alpha)q_v + \frac{\sum_j m_{v,j}}{\sqrt{k_v}},\\
h_v &= N\bigl((a_v+\Delta_v)/\sqrt{2}\bigr).
\end{aligned}
\end{equation}
Here $\rho_{v,j}$ is the learned edge-role vector, $p_j$ the fixed sinusoidal position vector scaled by $\num{\DTLfetchValue{study}{key}{graph_child_position_scale}{value}}$, and $\alpha$ a learned scalar. The parent feature $q_v$ sums embeddings for node kind and part of speech, with an unspecified tag for statistical nodes. Adding role and position before the nonlinearity makes messages sensitive to child order. The three backbones differ in how they compute the residual update $\Delta_v$:

\textbf{GIN.} Our Graph Isomorphism Network variant \citep{xu2018how} applies an MLP to the aggregate: $\Delta_v=\operatorname{MLP}(\operatorname{LayerNorm}(a_v))$. The MLP weights are shared across nodes. Varying its depth changes the transformation at each node while leaving the graph dependencies fixed. This is the backbone used for the Qwen3.8-27B held-out result.

\textbf{Graph CNN.} The local CNN and GraphTransformer operate on the unary and binary nodes of the BPE DAG. Both take an ordered sequence $X_v$ formed by applying LayerNorm to each child message in $M_v$ and adding a learned slot embedding. For a binary node, the CNN convolves across both children without padding and adds the mean of the two inputs as a residual. A pointwise residual block gives $\Delta_v$. A unary root skips the binary convolution and uses only the pointwise block.

\textbf{GraphTransformer.} A Transformer block with \num{\DTLfetchValue{study}{key}{local_graph_attention_heads}{value}} attention heads and a feed-forward layer \citep{vaswani2017attention} processes $X_v$. We average its output over the actual children to obtain $\Delta_v$. Attention is local to siblings of one parent; information reaches more distant ancestors through successive graph updates.
The plain Transformer and padded MLP baselines encode each complete character sequence and do not implement $F_{\mathrm{gf}}$ on shared nodes.

\subsection{Training and input replacement}
\label{sec:graph-training}

Figure~\ref{fig:embedding-fit} shows the supervision for one native ID. We train $\theta=(\theta_g,\theta_r)$ to match the direction of the original input row $e_t$, keeping both the character table $A$ and the base model fixed:

\begin{figure*}[t]
  \centering
  \includegraphics[width=160mm]{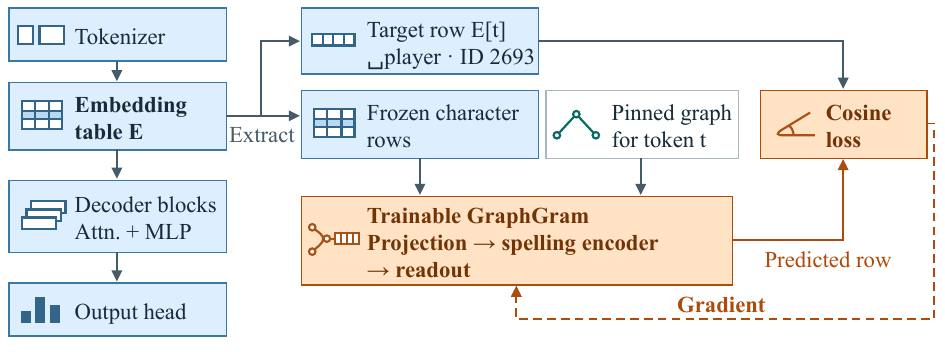}
  \caption{Fitting GraphGram to the frozen Qwen3.8-27B input table. The generator composes the source character vectors on the token's pinned spelling graph and predicts its target row. The dashed arrow traces the gradient to the trainable projection, encoder, and readout. The decoder blocks and output head are shown for context and do not run during fitting.}
  \label{fig:embedding-fit}
\end{figure*}

\begin{equation}
\mathcal{L}(\theta)=\frac{1}{|\mathcal{S}|}
\sum_{t\in\mathcal{S}} w_t\bigl[1-\cos(z_t,e_t)\bigr].
\end{equation}
Uniform reconstruction uses $w_t=1$. For frequency weighting, let $n_t$ be the observed token count and $\bar f$ the mean of $f_t=\sqrt{n_t+1}$ over $\mathcal{S}$. We set $w_t=(1+f_t/\bar f)/2$, sample rows uniformly, and apply the weight once per sampled loss.

At lookup, let $\mathcal{C}$ be the set of eligible single-character IDs, disjoint from $\mathcal{S}$, and $c(t)$ the character for $t\in\mathcal{C}$. We store the original norm $r_t=\lVert e_t\rVert_2$ for each selected row. The vector passed to the decoder is
\begin{equation}
\label{eq:input-lookup}
\widehat e_t =
\begin{cases}
r_t\,z_t/\lVert z_t\rVert_2, & t\in\mathcal{S},\\
A[c(t)], & t\in\mathcal{C},\\
E[t], & \text{otherwise}.
\end{cases}
\end{equation}
Norm restoration acts in the base model's embedding space, after readout; $N$ in Equation~\ref{eq:graph-update} acts on internal graph states. The lookup rejects nonfinite or near-zero predictions before rescaling. Single-character and fallback lookups bypass the generator entirely. All paths preserve native IDs, sequence positions, and the frozen output head.

\subsection{Runtime, accounting, and validation}

The frozen-decoder evaluations use a table overlay: the selected rows are reconstructed before scoring and looked up directly. These scores do not measure on-demand caching.

For on-demand lookup, the token LRU in Figure~\ref{fig:encoder-paths} stores the final $d$-dimensional, norm-restored vector under its native token ID. A hit bypasses the generator. On a miss, the encoder can still compute a shared node once for all token routes in the batch. Reusing that state across requests requires a separate constituent cache, implemented for the English BPE DAG grid backend and disabled by default. It stores an $H$-dimensional hidden state under the node ID of a fixed fitted graph. In Figure~\ref{fig:encoder-paths}, a previous lookup of the leading-space \texttt{play} token can leave its spelling constituent in this cache. On a token LRU miss for leading-space \texttt{player}, the encoder reuses that constituent if it is still resident and combines it with the \texttt{er} state in left-to-right order. Bare \texttt{play} has a different node ID. Readout and norm restoration use the requested token’s own root and norm.

At $b$ bytes per scalar, the selected dense rows occupy $|\mathcal{S}|db$ bytes. We compare them with the complete reconstruction export: character sources, weights, norms, routes, and grammar. Full-table accounting adds retained rows; whole-model accounting adds the decoder and output head, counting shared physical storage once \citep{press-wolf-2017-using}. Runtime memory also includes caches, indices, temporary tensors, and any resident original table. The overlay and the current on-demand wrapper retain the dense table; their memory use is distinct from the compact export size.

We report mean row cosine on the fitted rows. To measure decoder fidelity, we compare predictions after input replacement with those of the unchanged model on the same text; an exact-row identity control checks the lookup path. We report perplexity, forward KL divergence, next-token agreement, and code-generation pass rates. The held-out comparison uses exports fixed before test scoring.
\section{Experiments}
\label{sec:experiment}

\subsection{Experimental setup}

Table~\ref{tab:ascii-latin} compares Qwen3.8-27B and Qwen3.5-9B-Base on the reduced ASCII/Latin scope. The held-out Qwen3.8-27B comparison uses the full ASCII/Latin scope. Its untied BF16 input table has \num{\DTLfetchValue{study}{key}{teacher_rows}{value}} rows of dimension \num{\DTLfetchValue{study}{key}{teacher_dimension}{value}}. We select \num{\DTLfetchValue{derived}{key}{latin_rows}{value}} native IDs with canonical multi-character surfaces composed of ASCII and the declared Latin extension, excluding added control tokens. The set comprises \num{\DTLfetchValue{study}{key}{latin_ascii_letters}{value}} ASCII letter tokens, \num{\DTLfetchValue{study}{key}{latin_ascii_other}{value}} other ASCII sequences, \num{\DTLfetchValue{study}{key}{latin_extended_letters}{value}} extended Latin letter tokens, and \num{\DTLfetchValue{study}{key}{latin_extended_symbols}{value}} Latin/symbol sequences. Selection preserves case, whitespace, and diacritics and covers surfaces of \num{\DTLfetchValue{study}{key}{latin_min_codepoints}{value}}--\num{\DTLfetchValue{study}{key}{latin_max_codepoints}{value}} codepoints. All selected rows are fitted. GraphGram-GIN uses \num{\DTLfetchValue{study}{key}{latin_sources}{value}} frozen character vectors from the base model with exact single-character bypass. The graph variants use the same ordered BPE DAG, built with \num{\DTLfetchValue{study}{key}{latin_bpe_merges}{value}} learned merges.

\begin{table*}[t]
\centering
\footnotesize
\setlength{\tabcolsep}{1.3pt}
\ExplSyntaxOn
\cs_new:Npn \panel_group:w #1-#2\q_stop {\str_if_eq:nnF {#2}{original}{#1}}
\cs_new:Npn \PanelGroup #1{\panel_group:w #1\q_stop}
\TableRankSetup{panel}{\PanelGroup}{size_bytes,zh_size_bytes,ppl,kl,zh_ppl,zh_kl}
\newcommand{\PanelRow}[3]{#3 & #2 &
  \TableCell{panel}{#1}{size_bytes}{2}{1e-6} & \TableCell{panel}{#1}{cosine}{3}{1} &
  \TableCell{panel}{#1}{ppl}{2}{1} & \TableCell{panel}{#1}{kl}{3}{1} & \TableCell{panel}{#1}{agreement}{1}{100} &
  \TableCell{panel}{#1}{he}{1}{100} & \TableCell{panel}{#1}{heplus}{1}{100} &
  \TableCell{panel}{#1}{zh_size_bytes}{2}{1e-6} & \TableCell{panel}{#1}{zh_cosine}{3}{1} &
  \TableCell{panel}{#1}{zh_ppl}{2}{1} & \TableCell{panel}{#1}{zh_kl}{3}{1} & \TableCell{panel}{#1}{zh_agreement}{1}{100} \\}
\ExplSyntaxOff
\newcommand{\PanelBase}[1]{\multirow{11}{*}[-\dimexpr\aboverulesep+\cmidrulewidth+\belowrulesep\relax]{\shortstack[c]{#1}}}
\begin{tabular}{@{}clrrrrrrr|rrrrr@{}}
\toprule
& & \multicolumn{2}{c}{Latin rows} & \multicolumn{3}{c}{WikiText} &
\multicolumn{2}{c|}{HumanEval} & \multicolumn{2}{c}{Han rows} & \multicolumn{3}{c}{Chinese Wikipedia} \\
\cmidrule(lr){3-4}\cmidrule(lr){5-7}\cmidrule(lr){8-9}\cmidrule(lr){10-11}\cmidrule(l){12-14}
LLM Base & Method & \shortstack{Export\\MB $\downarrow$} & Cos.\ $\uparrow$ & PPL $\downarrow$ & KL $\downarrow$ &
Agr.\ $\uparrow$ & P@1 & +\,P@1 & \shortstack{Export\\MB $\downarrow$} & Cos.\ $\uparrow$ & PPL $\downarrow$ & KL $\downarrow$ & Agr.\ $\uparrow$ \\
\midrule
\PanelRow{27b-original}{Original Model}{\PanelBase{Qwen3.8-\\27B}}
\cmidrule(l){2-14}
\PanelRow{27b-gin}{GraphGram-GIN}{}
\PanelRow{27b-graph-cnn}{GraphGram-CNN}{}
\PanelRow{27b-graph-transformer}{GraphGram-Transformer}{}
\cmidrule(l){2-14}
\PanelRow{27b-transformer}{Plain Transformer}{}
\PanelRow{27b-mlp}{Padded MLP}{}
\PanelRow{27b-carvq}{CARVQ}{}
\PanelRow{27b-svd}{Centered SVD}{}
\PanelRow{27b-tt}{TT-matrix}{}
\PanelRow{27b-cp}{Grouped CP}{}
\PanelRow{27b-mimick}{MIMICK}{}
\midrule
\PanelRow{9b-original}{Original Model}{\PanelBase{Qwen3.5-\\9B-Base}}
\cmidrule(l){2-14}
\PanelRow{9b-gin}{GraphGram-GIN}{}
\PanelRow{9b-graph-cnn}{GraphGram-CNN}{}
\PanelRow{9b-graph-transformer}{GraphGram-Transformer}{}
\cmidrule(l){2-14}
\PanelRow{9b-transformer}{Plain Transformer}{}
\PanelRow{9b-mlp}{Padded MLP}{}
\PanelRow{9b-carvq}{CARVQ}{}
\PanelRow{9b-svd}{Centered SVD}{}
\PanelRow{9b-tt}{TT-matrix}{}
\PanelRow{9b-cp}{Grouped CP}{}
\PanelRow{9b-mimick}{MIMICK}{}
\bottomrule
\end{tabular}
\caption{Development results by frozen LLM. For each script, Export MB counts the reconstruction files on disk (the selected dense rows for the original model); Cos. is mean row cosine. WikiText and Chinese Wikipedia report perplexity, forward KL divergence, and next-token agreement (percent) against the original model. P@1 and +\,P@1 report pass@1 (\%) on the original HumanEval tests and the extended HumanEval+ tests, respectively, using the same completions; higher is better. Darker and lighter red mark the best and second-best distinct values per column among compressors of the same base model, ranked before rounding. Dashes denote unavailable or inapplicable measurements.}
\label{tab:ascii-latin}
\end{table*}

The held-out GraphGram-GIN variant uses an ordered BPE DAG with an eight-layer per-node composer, hidden width \num{\DTLfetchValue{study}{key}{gin_hidden}{value}}, and readout width \num{\DTLfetchValue{study}{key}{readout_width}{value}}. The loss applies the frequency weights in Section~\ref{sec:graph-training}, derived from a \num{\DTLfetchValue{study}{key}{dolma_million_tokens}{value}}-million-token Dolma sample tokenized with the base model's tokenizer \citep{dolma}. We measure row cosine on the fitted vocabulary and decoder fidelity on held-out text.

The principal direct baseline is our adaptation of CARVQ \citep{gou-etal-2025-carvq} to the same \num{\DTLfetchValue{derived}{key}{latin_rows}{value}} rows. It encodes \num{\DTLfetchValue{study}{key}{carvq_chunk_width}{value}}-value chunks in \num{\DTLfetchValue{study}{key}{carvq_stages}{value}} residual quantization stages with \num{\DTLfetchValue{study}{key}{carvq_centroids}{value}} centroids per stage and fits a shared corrective MLP with a \num{\DTLfetchValue{study}{key}{carvq_code_dimension}{value}}-dimensional learned code per token. CARVQ uses its decoded vectors directly.

\textbf{WikiText and forward KL.} We score the frozen BF16 decoder on a fixed subset of the validation split of WikiText-103 \citep{merity2017pointer}, using the \texttt{wikitext-103-raw-v1} release. Within each base model, the Latin development comparisons use the same \num{\DTLfetchValue{study}{key}{wiki_windows}{value}} windows from \num{\DTLfetchValue{study}{key}{wiki_articles}{value}} articles, totaling \num{\DTLfetchValue{study}{key}{wiki_positions}{value}} next-token prediction positions. At each position we compute \(D_{\mathrm{KL}}(p_{\mathrm{orig}} \,\|\, p_{\mathrm{repl}})\) over the full next-token vocabulary, where \(p_{\mathrm{orig}}\) is the saved original Qwen distribution and \(p_{\mathrm{repl}}\) is the distribution after input embedding replacement. We average these divergences across positions. We also report perplexity (PPL) and agreement with the original argmax. An exact-row identity overlay checks the replacement path against the saved original outputs.

\textbf{Held-out WikiText.} After fixing the candidate exports, we scored the full-scope Qwen3.8-27B panel on \num{\DTLfetchValue{study}{key}{heldout_articles}{value}} WikiText-103 test articles (\num{\DTLfetchValue{qwen}{key}{27b.latin.heldout.gin-d8-h512}{positions}} prediction positions). This sample includes the \num{\DTLfetchValue{study}{key}{reserved_positions}{value}} previously reserved positions. We average D8 perplexity across \num{\DTLfetchValue{qwen}{key}{27b.latin.heldout.gin-d8-h512}{n}} independently seeded fits on these same windows: mean PPL rises by \num[round-mode=places,round-precision=1]{\DTLfetchValue{derived}{key}{latin_heldout_d8_ppl_change_pct}{value}}\% relative to the original decoder.

\subsection{Compression and frozen model quality}

\textbf{Export storage.} In the full-scope Qwen3.8-27B study, the selected rows occupy \num{\DTLfetchValue{derived}{key}{latin_payload_bytes}{value}} bytes in the original BF16 table (\num[evaluate-expression, round-mode=places, round-precision=2]{100 * \DTLfetchValue{derived}{key}{latin_rows}{value} / \DTLfetchValue{study}{key}{teacher_rows}{value}}\% of its rows). Export sizes below count all files required to reconstruct the selected rows, including weights, frozen sources where applicable, norms, grammar and routes, or packed assignments, codebooks and the corrective adaptor. The evaluation overlay retains the dense input table. Its peak GPU allocation includes the frozen decoder and evaluation buffers; it does not measure the memory a compact deployment would occupy.
The D8 export gives \num[round-mode=places,round-precision=1]{\DTLfetchValue{derived}{key}{latin_heldout_d8_selected_ratio}{value}}$\times$ compression of the selected rows. On the same held-out text, mean perplexity is \num[round-mode=places,round-precision=2]{\DTLfetchValue{qwen}{key}{27b.latin.heldout.gin-d8-h512}{perplexity_avg}} for D8 and \num[round-mode=places,round-precision=2]{\DTLfetchValue{qwen}{key}{27b.latin.heldout.carvq2-k4}{perplexity_avg}} for CARVQ, although CARVQ has higher mean row cosine.

\textbf{Comparison across base models.} For each base model in Table~\ref{tab:ascii-latin}, we fit the compressors on the same \num{\DTLfetchValue{panel}{key}{27b-gin}{target_rows}} ASCII/Latin rows. We exclude selected whitespace, punctuation, and code-related tokens from both fitting and reconstruction and retain their exact vectors at inference. We adjust encoder widths, factorization ranks, and the CARVQ codebook budget where feasible to keep parameter sizes comparable. Table~\ref{tab:ascii-latin} reports the resulting export sizes. In the evaluated configurations, GraphGram-GIN, GraphGram-CNN, GraphGram-Transformer, the plain Transformer, the padded MLP, centered SVD, TT-matrix, and grouped CP rescale reconstructed rows to their stored original norms. CARVQ and MIMICK use their outputs without rescaling.

For the Latin results in Table~\ref{tab:ascii-latin}, we show seed \num{\DTLfetchValue{study}{key}{training_seed}{value}} for seeded Latin methods and the single fixed TT-matrix fit. GraphGram-GIN uses the D4 reference; the graph CNN and graph Transformer use the same BPE DAG. WikiText and code generation use the same Latin export for each row. We score each generated solution with both the original HumanEval tests \citep{chen2021evaluating} and the extended HumanEval+ tests from EvalPlus \citep{liu2023evalplus}, using one greedy completion per prompt in a single trial per configuration.

For \textbf{Chinese Wikipedia} (\texttt{20231101.zh}) \citep{wikimedia2023zhwiki}, we evaluate separate fits on native token IDs whose spellings consist entirely of multiple Han characters. These target IDs have no overlap with the reduced ASCII/Latin target IDs; single-character sources are distinct from the rows being fitted. We score the Chinese development sample with the same three metrics as English WikiText, using the unchanged model as the reference on each corpus. Absolute perplexities across the two corpora are not directly comparable.

\textbf{Training with and without syntax rows.} On Qwen3.5-9B-Base, we compare two GraphGram-GIN D8 fits at seed \num{\DTLfetchValue{study}{key}{training_seed}{value}}. Both use exact lookup for the same syntax IDs during prompting and generation. Including these rows in training yields \num{\DTLfetchValue{study}{key}{syntax_included_he}{value}} HumanEval passes and \num{\DTLfetchValue{study}{key}{syntax_included_heplus}{value}} HumanEval+ passes; excluding them yields \num{\DTLfetchValue{study}{key}{syntax_excluded_he}{value}} and \num{\DTLfetchValue{study}{key}{syntax_excluded_heplus}{value}}, respectively, on the same \num{\DTLfetchValue{study}{key}{syntax_tasks}{value}} tasks. HumanEval informed the choice of excluded tokens, so this comparison is diagnostic.
\section{Conclusion}
On Qwen3.8-27B, GraphGram reconstructs the selected ASCII/Latin input rows from a shared spelling graph. The dense rows occupy \num[round-mode=places,round-precision=1]{\DTLfetchValue{derived}{key}{latin_heldout_d8_selected_ratio}{value}} times as many bytes as the complete GIN export; replacing them raises mean held-out WikiText-103 perplexity by \num[round-mode=places,round-precision=1]{\DTLfetchValue{derived}{key}{latin_heldout_d8_ppl_change_pct}{value}}\% relative to the unchanged decoder. Our CARVQ adaptation more closely matches the original row directions, yet yields higher perplexity. Selecting a compressor by row cosine alone would have favored CARVQ in this comparison.

The storage comparison counts the files needed to reconstruct the selected rows. We evaluated decoder quality with those rows reconstructed in advance, so these results do not establish a reduction in resident GPU memory or lookup latency.

\paragraph{Future work.} Flash-Next's auxiliary $n$-gram table is indexed by token histories. Extending GraphGram to that table would require reconstructing an entry from a sequence of token IDs rather than the spelling of one token.

\input{main.bbl}
\end{document}

%% file: results-data.tex
\ExplSyntaxOn
\prop_gset_from_keyval:Nn \g__csv_values_prop {
  panel/27b-carvq/agreement = {0.8516845703125},
  panel/27b-carvq/cosine = {0.6104334247012073},
  panel/27b-carvq/he = {0.774390243902439},
  panel/27b-carvq/heplus = {0.6951219512195121},
  panel/27b-carvq/kl = {0.12801984008626285},
  panel/27b-carvq/ppl = {12.208258365971789},
  panel/27b-carvq/size_bytes = {71626634},
  panel/27b-carvq/zh_agreement = {0.9097900390625},
  panel/27b-carvq/zh_cosine = {0.6279508714050017},
  panel/27b-carvq/zh_kl = {0.058650991245482315},
  panel/27b-carvq/zh_ppl = {10.426405576924303},
  panel/27b-carvq/zh_size_bytes = {32584434},
  panel/27b-cp/agreement = {0.167236328125},
  panel/27b-cp/cosine = {0.2775264726375522},
  panel/27b-cp/he = {0.0},
  panel/27b-cp/heplus = {0.0},
  panel/27b-cp/kl = {5.506101139775481},
  panel/27b-cp/ppl = {2674.926525178858},
  panel/27b-cp/size_bytes = {49625623},
  panel/27b-cp/zh_agreement = {0.610107421875},
  panel/27b-cp/zh_cosine = {0.37746591340070684},
  panel/27b-cp/zh_kl = {1.1511083212853233},
  panel/27b-cp/zh_ppl = {29.770541315902523},
  panel/27b-cp/zh_size_bytes = {32512402},
  panel/27b-gin/agreement = {0.8861083984375},
  panel/27b-gin/cosine = {0.3557715377526747},
  panel/27b-gin/he = {0.7378048780487805},
  panel/27b-gin/heplus = {0.6585365853658537},
  panel/27b-gin/kl = {0.09665285301993566},
  panel/27b-gin/ppl = {12.16314592532468},
  panel/27b-gin/size_bytes = {38753826},
  panel/27b-gin/target_rows = {141061},
  panel/27b-gin/zh_agreement = {0.9185791015625},
  panel/27b-gin/zh_cosine = {0.4911319017671043},
  panel/27b-gin/zh_kl = {0.04760530984315371},
  panel/27b-gin/zh_ppl = {10.399449554725802},
  panel/27b-gin/zh_size_bytes = {88139560},
  panel/27b-graph-cnn/agreement = {0.89697265625},
  panel/27b-graph-cnn/cosine = {0.3748274734756945},
  panel/27b-graph-cnn/he = {0.7439024390243902},
  panel/27b-graph-cnn/heplus = {0.676829268292683},
  panel/27b-graph-cnn/kl = {0.0788272118279211},
  panel/27b-graph-cnn/ppl = {11.978682981318554},
  panel/27b-graph-cnn/size_bytes = {41908311},
  panel/27b-graph-cnn/zh_agreement = {0.9249267578125},
  panel/27b-graph-cnn/zh_cosine = {0.5183910019058592},
  panel/27b-graph-cnn/zh_kl = {0.03931512714805926},
  panel/27b-graph-cnn/zh_ppl = {10.302336545183403},
  panel/27b-graph-cnn/zh_size_bytes = {91294061},
  panel/27b-graph-transformer/agreement = {0.883544921875},
  panel/27b-graph-transformer/cosine = {0.3606026838099052},
  panel/27b-graph-transformer/he = {0.7439024390243902},
  panel/27b-graph-transformer/heplus = {0.6585365853658537},
  panel/27b-graph-transformer/kl = {0.09030260222124699},
  panel/27b-graph-transformer/ppl = {12.138200640199349},
  panel/27b-graph-transformer/size_bytes = {40860841},
  panel/27b-graph-transformer/zh_agreement = {},
  panel/27b-graph-transformer/zh_cosine = {},
  panel/27b-graph-transformer/zh_kl = {},
  panel/27b-graph-transformer/zh_ppl = {},
  panel/27b-graph-transformer/zh_size_bytes = {},
  panel/27b-mimick/agreement = {0.2735595703125},
  panel/27b-mimick/cosine = {0.13576459076080585},
  panel/27b-mimick/he = {},
  panel/27b-mimick/heplus = {},
  panel/27b-mimick/kl = {3.6111401053989094},
  panel/27b-mimick/ppl = {407.24474757290733},
  panel/27b-mimick/size_bytes = {428896158},
  panel/27b-mimick/zh_agreement = {0.55517578125},
  panel/27b-mimick/zh_cosine = {0.13078362852163092},
  panel/27b-mimick/zh_kl = {1.4702744060945951},
  panel/27b-mimick/zh_ppl = {39.47514085414883},
  panel/27b-mimick/zh_size_bytes = {430282041},
  panel/27b-mlp/agreement = {0.1341552734375},
  panel/27b-mlp/cosine = {0.16411238213355397},
  panel/27b-mlp/he = {0.0},
  panel/27b-mlp/heplus = {0.0},
  panel/27b-mlp/kl = {6.277426854705478},
  panel/27b-mlp/ppl = {5729.286388260131},
  panel/27b-mlp/size_bytes = {39123141},
  panel/27b-mlp/zh_agreement = {0.734619140625},
  panel/27b-mlp/zh_cosine = {0.3013160514422018},
  panel/27b-mlp/zh_kl = {0.4822341282332455},
  panel/27b-mlp/zh_ppl = {15.039917035056552},
  panel/27b-mlp/zh_size_bytes = {92450407},
  panel/27b-original/agreement = {1.0},
  panel/27b-original/cosine = {},
  panel/27b-original/he = {0.774390243902439},
  panel/27b-original/heplus = {0.6829268292682927},
  panel/27b-original/kl = {0.0},
  panel/27b-original/ppl = {11.279246495140029},
  panel/27b-original/size_bytes = {1444464640},
  panel/27b-original/zh_agreement = {1.0},
  panel/27b-original/zh_cosine = {},
  panel/27b-original/zh_kl = {0.0},
  panel/27b-original/zh_ppl = {10.095709959961399},
  panel/27b-original/zh_size_bytes = {491530240},
  panel/27b-svd/agreement = {0.69921875},
  panel/27b-svd/cosine = {0.4125815513565869},
  panel/27b-svd/he = {0.6585365853658537},
  panel/27b-svd/heplus = {0.5975609756097561},
  panel/27b-svd/kl = {0.5107968717385926},
  panel/27b-svd/ppl = {17.67676584178823},
  panel/27b-svd/size_bytes = {88265037},
  panel/27b-svd/zh_agreement = {0.8924560546875},
  panel/27b-svd/zh_cosine = {0.44102221851319906},
  panel/27b-svd/zh_kl = {0.06861081676185912},
  panel/27b-svd/zh_ppl = {10.429486624997896},
  panel/27b-svd/zh_size_bytes = {32480441},
  panel/27b-transformer/agreement = {0.8765869140625},
  panel/27b-transformer/cosine = {0.35768848675855713},
  panel/27b-transformer/he = {0.7195121951219512},
  panel/27b-transformer/heplus = {0.6402439024390244},
  panel/27b-transformer/kl = {0.10398288891600124},
  panel/27b-transformer/ppl = {12.238878881003766},
  panel/27b-transformer/size_bytes = {35162997},
  panel/27b-transformer/zh_agreement = {0.9012451171875},
  panel/27b-transformer/zh_cosine = {0.473208796724434},
  panel/27b-transformer/zh_kl = {0.0713379493949221},
  panel/27b-transformer/zh_ppl = {10.56561287476866},
  panel/27b-transformer/zh_size_bytes = {85716375},
  panel/27b-tt/agreement = {0.15234375},
  panel/27b-tt/cosine = {0.24469287277073007},
  panel/27b-tt/he = {0.006097560975609756},
  panel/27b-tt/heplus = {0.006097560975609756},
  panel/27b-tt/kl = {5.773651886671352},
  panel/27b-tt/ppl = {3418.2574762056565},
  panel/27b-tt/size_bytes = {49864201},
  panel/27b-tt/zh_agreement = {0.6124267578125},
  panel/27b-tt/zh_cosine = {0.3010062782745756},
  panel/27b-tt/zh_kl = {1.1262470720894826},
  panel/27b-tt/zh_ppl = {28.729792360920005},
  panel/27b-tt/zh_size_bytes = {32516753},
  panel/9b-carvq/agreement = {0.622802734375},
  panel/9b-carvq/cosine = {0.6134062363995292},
  panel/9b-carvq/he = {0.29878048780487804},
  panel/9b-carvq/heplus = {0.25609756097560976},
  panel/9b-carvq/kl = {0.8515108506898403},
  panel/9b-carvq/ppl = {27.149541171192624},
  panel/9b-carvq/size_bytes = {58399434},
  panel/9b-carvq/zh_agreement = {0.8541259765625},
  panel/9b-carvq/zh_cosine = {0.6297527560967525},
  panel/9b-carvq/zh_kl = {0.11424051593151453},
  panel/9b-carvq/zh_ppl = {11.296126369199799},
  panel/9b-carvq/zh_size_bytes = {26495666},
  panel/9b-cp/agreement = {0.1312255859375},
  panel/9b-cp/cosine = {0.2922864654546358},
  panel/9b-cp/he = {0.0},
  panel/9b-cp/heplus = {0.0},
  panel/9b-cp/kl = {6.130197322655647},
  panel/9b-cp/ppl = {5343.633342353802},
  panel/9b-cp/size_bytes = {42635481},
  panel/9b-cp/zh_agreement = {0.584716796875},
  panel/9b-cp/zh_cosine = {0.3952826391134699},
  panel/9b-cp/zh_kl = {1.2632086600936936},
  panel/9b-cp/zh_ppl = {35.10402117563736},
  panel/9b-cp/zh_size_bytes = {27882416},
  panel/9b-gin/agreement = {0.84814453125},
  panel/9b-gin/cosine = {0.3716290585469632},
  panel/9b-gin/he = {0.4451219512195122},
  panel/9b-gin/heplus = {0.38414634146341464},
  panel/9b-gin/kl = {0.14079941111568417},
  panel/9b-gin/ppl = {13.657942834446537},
  panel/9b-gin/size_bytes = {32962072},
  panel/9b-gin/zh_agreement = {0.8857421875},
  panel/9b-gin/zh_cosine = {0.49589487473613675},
  panel/9b-gin/zh_kl = {0.0751515338973566},
  panel/9b-gin/zh_ppl = {11.017605238366611},
  panel/9b-gin/zh_size_bytes = {71784232},
  panel/9b-graph-cnn/agreement = {0.86279296875},
  panel/9b-graph-cnn/cosine = {0.3924496333596564},
  panel/9b-graph-cnn/he = {0.4817073170731707},
  panel/9b-graph-cnn/heplus = {0.4146341463414634},
  panel/9b-graph-cnn/kl = {0.12033668250283841},
  panel/9b-graph-cnn/ppl = {13.510493308112984},
  panel/9b-graph-cnn/size_bytes = {36116565},
  panel/9b-graph-cnn/zh_agreement = {0.896728515625},
  panel/9b-graph-cnn/zh_cosine = {0.5251110184379166},
  panel/9b-graph-cnn/zh_kl = {0.06156722013938777},
  panel/9b-graph-cnn/zh_ppl = {10.94732918889581},
  panel/9b-graph-cnn/zh_size_bytes = {74938733},
  panel/9b-graph-transformer/agreement = {0.8558349609375},
  panel/9b-graph-transformer/cosine = {0.37682944611905433},
  panel/9b-graph-transformer/he = {0.5},
  panel/9b-graph-transformer/heplus = {0.4268292682926829},
  panel/9b-graph-transformer/kl = {0.1336188246892155},
  panel/9b-graph-transformer/ppl = {13.613472984467528},
  panel/9b-graph-transformer/size_bytes = {35069095},
  panel/9b-graph-transformer/zh_agreement = {0.889404296875},
  panel/9b-graph-transformer/zh_cosine = {0.5061303439766106},
  panel/9b-graph-transformer/zh_kl = {0.06810576941742177},
  panel/9b-graph-transformer/zh_ppl = {11.014130284963453},
  panel/9b-graph-transformer/zh_size_bytes = {73891255},
  panel/9b-mimick/agreement = {0.162109375},
  panel/9b-mimick/cosine = {0.1444805026220073},
  panel/9b-mimick/he = {0.0},
  panel/9b-mimick/heplus = {0.0},
  panel/9b-mimick/kl = {5.028667285277777},
  panel/9b-mimick/ppl = {1854.230964474156},
  panel/9b-mimick/size_bytes = {276230046},
  panel/9b-mimick/zh_agreement = {0.515380859375},
  panel/9b-mimick/zh_cosine = {0.13263002980028754},
  panel/9b-mimick/zh_kl = {1.741565838880134},
  panel/9b-mimick/zh_ppl = {55.69018280779119},
  panel/9b-mimick/zh_size_bytes = {277615929},
  panel/9b-mlp/agreement = {0.1119384765625},
  panel/9b-mlp/cosine = {0.17321429637682403},
  panel/9b-mlp/he = {0.0},
  panel/9b-mlp/heplus = {0.0},
  panel/9b-mlp/kl = {7.251173953340626},
  panel/9b-mlp/ppl = {16677.599286633842},
  panel/9b-mlp/size_bytes = {32008389},
  panel/9b-mlp/zh_agreement = {0.6654052734375},
  panel/9b-mlp/zh_cosine = {0.30266008650477866},
  panel/9b-mlp/zh_kl = {0.7231758362749733},
  panel/9b-mlp/zh_ppl = {20.300655588374575},
  panel/9b-mlp/zh_size_bytes = {74227303},
  panel/9b-original/agreement = {1.0},
  panel/9b-original/cosine = {},
  panel/9b-original/he = {0.6097560975609756},
  panel/9b-original/heplus = {0.5060975609756098},
  panel/9b-original/kl = {0.0},
  panel/9b-original/ppl = {11.989798162059685},
  panel/9b-original/size_bytes = {1155571712},
  panel/9b-original/zh_agreement = {1.0},
  panel/9b-original/zh_cosine = {},
  panel/9b-original/zh_kl = {0.0},
  panel/9b-original/zh_ppl = {10.366943499686453},
  panel/9b-original/zh_size_bytes = {393224192},
  panel/9b-svd/agreement = {0.428955078125},
  panel/9b-svd/cosine = {0.4263146833421472},
  panel/9b-svd/he = {0.06097560975609756},
  panel/9b-svd/heplus = {0.04878048780487805},
  panel/9b-svd/kl = {1.795444062339612},
  panel/9b-svd/ppl = {71.13733622692308},
  panel/9b-svd/size_bytes = {87652687},
  panel/9b-svd/zh_agreement = {0.8404541015625},
  panel/9b-svd/zh_cosine = {0.44357957958498206},
  panel/9b-svd/zh_kl = {0.1334248761002737},
  panel/9b-svd/zh_ppl = {11.613761311620058},
  panel/9b-svd/zh_size_bytes = {31860714},
  panel/9b-transformer/agreement = {0.8438720703125},
  panel/9b-transformer/cosine = {0.37258810561837397},
  panel/9b-transformer/he = {0.5121951219512195},
  panel/9b-transformer/heplus = {0.43902439024390244},
  panel/9b-transformer/kl = {0.1475932467183828},
  panel/9b-transformer/ppl = {13.755314843729371},
  panel/9b-transformer/size_bytes = {29895541},
  panel/9b-transformer/zh_agreement = {0.8641357421875},
  panel/9b-transformer/zh_cosine = {0.47549765561474394},
  panel/9b-transformer/zh_kl = {0.10877040127112358},
  panel/9b-transformer/zh_ppl = {11.356266682718461},
  panel/9b-transformer/zh_size_bytes = {69885335},
  panel/9b-tt/agreement = {0.115966796875},
  panel/9b-tt/cosine = {0.261464100520705},
  panel/9b-tt/he = {0.0},
  panel/9b-tt/heplus = {0.0},
  panel/9b-tt/kl = {6.869378846885283},
  panel/9b-tt/ppl = {11415.888920917145},
  panel/9b-tt/size_bytes = {41717003},
  panel/9b-tt/zh_agreement = {0.593017578125},
  panel/9b-tt/zh_cosine = {0.3351039619263648},
  panel/9b-tt/zh_kl = {1.1665709504704695},
  panel/9b-tt/zh_ppl = {32.232598050974964},
  panel/9b-tt/zh_size_bytes = {32182054},
  qwen/27b.latin.heldout.carvq2-k4/mean_cosine_avg = {0.6121762020518672},
  qwen/27b.latin.heldout.carvq2-k4/perplexity_avg = {11.58276052115254},
  qwen/27b.latin.heldout.gin-d8-h512/export_bytes_avg = {40873812},
  qwen/27b.latin.heldout.gin-d8-h512/mean_cosine_avg = {0.3693779721208252},
  qwen/27b.latin.heldout.gin-d8-h512/n = {5},
  qwen/27b.latin.heldout.gin-d8-h512/perplexity_avg = {10.959237066497451},
  qwen/27b.latin.heldout.gin-d8-h512/positions = {59392},
  qwen/27b.latin.heldout.original/perplexity_avg = {10.238898101277561},
  study/bf16_bytes_per_value/value = {2},
  study/carvq_centroids/value = {4},
  study/carvq_chunk_width/value = {8},
  study/carvq_code_dimension/value = {16},
  study/carvq_stages/value = {2},
  study/dolma_million_tokens/value = {50},
  study/gin_hidden/value = {512},
  study/graph_child_position_scale/value = {0.1},
  study/graph_rms_epsilon/value = {1e-6},
  study/heldout_articles/value = {58},
  study/latin_ascii_letters/value = {104035},
  study/latin_ascii_other/value = {23598},
  study/latin_bpe_merges/value = {1024},
  study/latin_extended_letters/value = {14019},
  study/latin_extended_symbols/value = {88},
  study/latin_max_codepoints/value = {128},
  study/latin_min_codepoints/value = {2},
  study/latin_sources/value = {267},
  study/local_graph_attention_heads/value = {4},
  study/readout_width/value = {2048},
  study/reserved_positions/value = {32768},
  study/syntax_excluded_he/value = {83},
  study/syntax_excluded_heplus/value = {72},
  study/syntax_included_he/value = {79},
  study/syntax_included_heplus/value = {66},
  study/syntax_tasks/value = {164},
  study/teacher_dimension/value = {5120},
  study/teacher_rows/value = {248320},
  study/training_seed/value = {42},
  study/wiki_articles/value = {8},
  study/wiki_positions/value = {8192},
  study/wiki_windows/value = {32},
}
\ExplSyntaxOff